\documentclass[11pt,letterpaper]{article}

\usepackage[T1]{fontenc}
\usepackage{lmodern}
\usepackage[margin=0.9in]{geometry}
\usepackage{amsmath,amssymb}
\usepackage{graphicx}
\usepackage{booktabs,multirow}
\usepackage{subcaption}
\usepackage[hyphens]{url}
\usepackage[section]{placeins}
\usepackage{adjustbox}
\usepackage{microtype}
\usepackage[numbers,sort&compress]{natbib}
\usepackage{xcolor}
\definecolor{linkblue}{RGB}{26,64,119}
\usepackage[colorlinks=true,allcolors=linkblue]{hyperref}
\hypersetup{
  pdftitle={FuseBack: Fusion-to-Encoder Feedback for RGB--IR Object Detection},
  pdfauthor={Xianhui Liu, Kunyu Peng, Siqi Jiang, Qingzhuo Wang, Hanli Wang, Rui Feng},
  pdfkeywords={RGB-IR object detection, multimodal fusion, feedback mechanism, frequency-domain purification, UAV detection, benchmark dataset}
}

\title{\textbf{FuseBack: Fusion-to-Encoder Feedback\\for RGB--IR Object Detection}}
\author{Xianhui Liu \quad Kunyu Peng \quad Siqi Jiang \quad
        Qingzhuo Wang \quad Hanli Wang \quad Rui Feng}
\date{}

\begin{document}
\maketitle

\begin{abstract}
RGB--infrared (RGB--IR) object detection enables robust perception under adverse illumination by leveraging the complementary properties of visible and thermal imagery. However, existing methods largely follow one-way feed-forward pipelines, in which fused multimodal semantics are used only for downstream detection and never refine the upstream modality-specific representations. Degraded features therefore persist uncorrected and carry spectral noise and background clutter into fusion as cross-modal interference.
We propose FuseBack, a feedback-driven framework that establishes an explicit fusion-to-encoder feedback path: the fused semantics obtained at one pyramid level are fed back as a top-down corrective signal that guides modality-specific feature extraction at the next level, within a single forward pass. A Spectro-Semantic Purifier (SSP) suppresses spectral noise and background clutter before fusion, and a Modality-Decoupled Fusion Feedback (MDFF) module fuses decoupled shared and specific representations and routes the fused consensus back to recalibrate the modality-specific encoders.
To stress-test fusion on tiny targets, we further introduce UAV2UAV, the first large-scale geometrically aligned RGB--IR air-to-air benchmark for multi-rotor UAV detection, with 11,203 aligned pairs spanning day--night conditions and every target under 5\% of the image area.
FuseBack achieves state-of-the-art results on LLVIP and UAV2UAV and the best mAP@50 on FLIR, generalizes to one-stage, two-stage, and transformer-based detectors, and measurably raises the target-to-background distinctiveness of the features it refines.

\medskip
\noindent\textbf{Keywords:} RGB--infrared object detection, multimodal fusion,
feedback mechanism, frequency-domain purification, UAV detection, benchmark dataset.
\end{abstract}

\section{Introduction}
\label{sec:intro}

\begin{figure}[!htbp]
    \centering
    \includegraphics[width=0.75\textwidth]{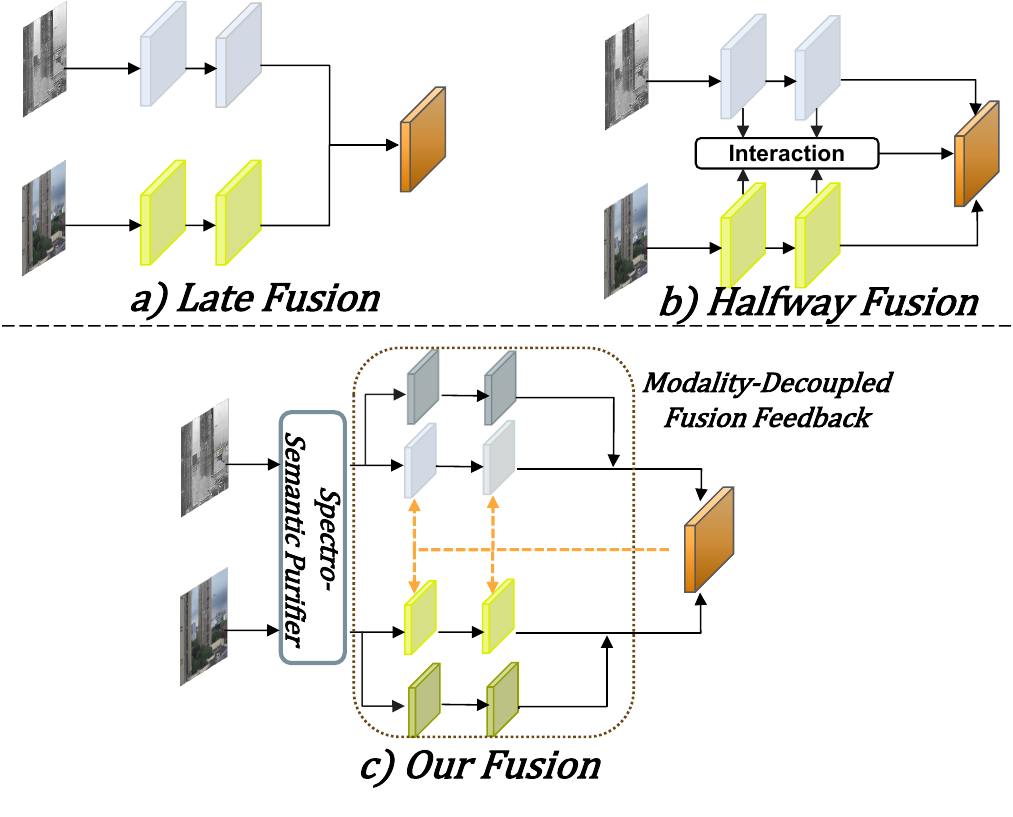}
    \caption{Comparison of RGB--IR fusion structures. (a) Late fusion and (b) halfway fusion are one-way: fused semantics never return to the encoders. (c) FuseBack purifies each modality before fusion and feeds the fused consensus back to guide modality-specific extraction.}
    \label{fig:comparsion_of_methods}
\end{figure}

Object detectors that rely solely on visible imagery often fail under poor illumination or low visual contrast~\citep{LLVIP,FLIR}. RGB--infrared (RGB--IR) detection mitigates this by pairing rich RGB texture and structure with thermal radiation that remains stable under illumination changes, and has become a standard setting for all-day perception in surveillance, autonomous driving, and aerial monitoring.

Despite this complementarity, effectively integrating the two modalities remains challenging. Most RGB--IR detection frameworks follow a feed-forward paradigm: modality-specific encoders extract features, which are then fused and passed to the detection head. Although many works enhance cross-modal attention, alignment, and modality-specific representation learning~\citep{ICAFusion, rsdet, zhang2023cmx, yuan2025unirgbir}, the information flow remains strictly one-way, from extraction to fusion to prediction (Fig.~\ref{fig:comparsion_of_methods}(a,b)).

This open-loop design creates a structural bottleneck. When a faint structure is ambiguous within one modality, no single-modality encoder, however well trained, can access the consolidated cross-modal evidence needed to distinguish target from clutter; in a one-way pipeline, that evidence emerges only after fusion, too late to guide upstream extraction. Mid-encoder exchanges (Fig.~\ref{fig:comparsion_of_methods}(b)) do inject cross-modal features earlier, but the exchange remains raw and unarbitrated, without assessing either modality's reliability. Top-down feedback is a well-established remedy in unimodal vision~\citep{cao2015look,zamir2017feedback,qiao2021detectors}, yet it has not been used to let the \emph{fused} multimodal consensus steer the modality-specific encoders.

To overcome this bottleneck, we propose \textbf{FuseBack}, an RGB--IR detection framework that establishes an explicit fusion-to-encoder feedback path (Fig.~\ref{fig:comparsion_of_methods}(c)). Rather than treating fusion as a terminal aggregation step, FuseBack uses fused representations as corrective guidance that progressively refines modality-specific feature extraction.
The feedback is a \emph{per-forward-pass, top-down recalibration}, with no test-time iteration, recurrent unrolling, separate teacher network, or distillation loss. Because fused semantics can still carry modality-specific noise and background clutter, FuseBack separates the correction into two stages: before fusion, a \textbf{Spectro-Semantic Purifier (SSP)} suppresses noise and clutter identifiable within each modality; after fusion, a \textbf{Modality-Decoupled Fusion Feedback (MDFF)} module adaptively fuses decoupled representations and feeds the fused consensus back to bias each modality-specific encoder toward target-consistent structures and away from clutter.

To stress-test fusion where it is hardest, we introduce \textbf{UAV2UAV}, the first large-scale geometrically aligned RGB--IR air-to-air benchmark for multi-rotor detection (Section~\ref{sec:uav2uav}): 11,203 aligned pairs spanning full day--night conditions, with every target under 5\% of the image area, which is the regime where single-modality evidence is weakest and fused guidance matters most. FuseBack itself carries no air-to-air-specific priors: method and benchmark couple through difficulty rather than tailoring (Section~\ref{sec:experiment}).

\textbf{Our contributions are summarized as follows:}
\begin{itemize}
    \item We introduce \textbf{FuseBack}, an RGB--IR detection framework with an explicit \textbf{fusion-to-encoder feedback path}: fused representations are fed back as top-down corrective guidance to refine modality-specific feature extraction, supported by spectro-semantic purification before fusion and shared--specific decoupling during fusion.

    \item We construct \textbf{UAV2UAV}, the first large-scale geometrically aligned RGB--IR air-to-air benchmark for multi-rotor detection, with tiny targets, diverse viewpoints and flight patterns, and full day--night coverage.

    \item Extensive experiments on \textbf{LLVIP}, \textbf{FLIR}, and \textbf{UAV2UAV} demonstrate state-of-the-art results on LLVIP and UAV2UAV, the best mAP@50 on FLIR, and consistent gains across YOLOv5l/YOLOv8l instantiations, Faster R-CNN, and Deformable DETR. Representation-level analysis further shows that the feedback raises target-to-background distinctiveness most for the initially weaker modality.
\end{itemize}

The rest of the paper is organized as follows. Section~\ref{sec:Related_Works} reviews related work, Section~\ref{sec:uav2uav} describes the UAV2UAV benchmark, Section~\ref{sec:methods} presents FuseBack, Section~\ref{sec:experiment} reports experiments and analyses, Section~\ref{sec:limitations} discusses limitations, and Section~\ref{sec:conclusion} concludes the paper.

\section{Related Work}
\label{sec:Related_Works}

\subsection{RGB--IR Fusion Methods}

Existing RGB--IR methods span \textit{early}, \textit{mid}, and \textit{late} fusion, including recent unified frameworks~\citep{yuan2025unirgbir}. Early fusion combines modalities at the input level~\citep{Xu2021DRF,Zhang2024rethinking,Cao2023multimodal} but is sensitive to misalignment and weak in semantic interaction, while late fusion delays interaction until the prediction stage~\citep{chen2022multimodal}.

Mid-level fusion dominates and splits into two threads. One enriches the fusion machinery itself: ICAFusion~\citep{ICAFusion} iteratively exchanges cross-modal attention, cyclic fuse-and-refine~\citep{zhang2020cyclic} alternately refines each modality with the same-level fused feature, and others add coarse-to-fine selection (RSDet~\citep{rsdet}), cross-reconstruction (FreeFusion~\citep{Zhao2025FreeFusion}), conflict- or specificity-awareness~\citep{he2023multispectral,Sun2025}, state-space interaction (Fusion-Mamba~\citep{Dong-Fusion-Mamba-2024}, wavelet-domain WaveMamba~\citep{wavemamba}), and illumination-guided alignment (IGIANet~\citep{igianet}). The other improves what feeds fusion: MBNet~\citep{zhou2020improving} balances modalities through differential guidance, and M$^2$D-LIF~\citep{zhao2025rethinking} shows that robust fusion rests on strong modality-specific features.

Yet in both threads, interaction remains single-level: even cyclic refinement reuses the fused feature of that level rather than guiding later encoder stages. FuseBack instead routes one level's fused consensus back to the next level's single-modality extraction, forming explicit fusion-to-encoder feedback that recalibrates the encoders themselves.

\subsection{Feedback and Top-Down Mechanisms in Vision}

Feedback has a long history in visual recognition. Feedback CNNs re-weight hidden neurons with top-down signals~\citep{cao2015look}, and Feedback Networks~\citep{zamir2017feedback} and SRFBN~\citep{li2019srfbn} unroll a recurrent block over several iterations so that high-level outputs refine low-level states. In detection, top-down modulation~\citep{shrivastava2016beyond} propagates contextual features back to lower layers, CBNet~\citep{liu2020cbnet} composes multiple backbones so that the outputs of one feed the next, and DetectoRS~\citep{qiao2021detectors} feeds feature-pyramid outputs back into the backbone through a recursive pass.
These designs are unimodal: the feedback signal is a deeper or later version of the \emph{same} stream, and most of them pay for it with extra unrolled iterations or repeated backbone passes. FuseBack differs in both respects. The feedback operand is the \emph{fused cross-modal consensus}, which neither single-modality stream contains on its own, and it is routed from level $\ell$ to the level-$(\ell{+}1)$ modality-specific encoder within a single forward pass, without recursion.

\subsection{RGB--IR Detection Benchmarks}

Ground-level suites dominate RGB--IR evaluation: LLVIP~\citep{LLVIP} pairs low-light surveillance footage of pedestrians, and FLIR~\citep{FLIR} covers vehicle-mounted driving scenes. LLVIP in particular is close to saturation (mAP@50 approaching 98), leaving recent fusion designs separated by fractions of a point. Air-to-ground datasets image ground vehicles from aerial viewpoints, from the small NIR set VEDAI~\citep{vedai} to the large drone-based DroneVehicle~\citep{DroneVehicle} and condition-diverse ATR-UMOD~\citep{chen2025fusionmeetsdiverseconditions}, but their targets remain comparatively large. The regime that most stresses fusion, tiny airborne targets with weak single-modality evidence, still lacks an aligned RGB--IR testbed: Det-Fly~\citep{Det-Fly} offers air-to-air imagery but is visible-only, MMFW-UAV~\citep{MMFW-UAV} provides RGB--IR pairs but only for fixed-wing platforms, and the multi-sensor collection of \citet{tavaris2025multi} is small and unaligned (Section~\ref{sec:uav2uav}).

\section{UAV2UAV Benchmark}
\label{sec:uav2uav}

\subsection{Construction}
\label{subsec:uav2uav_construction}

\textbf{Motivation.}
UAV2UAV fills the testbed gap identified above (Section~\ref{sec:Related_Works}) while providing the stress test our method needs: air-to-air multi-rotor detection, where every target falls in the COCO small or medium range (none large), against sky, terrain, and urban clutter across the full day--night cycle.

\noindent\textbf{Data collection.}
UAV2UAV is collected with a dual-UAV setup: the observer, a DJI M300 carrying a Zenmuse H20T module (a 20\,MP RGB camera plus a thermal sensor), records a second multi-rotor target across four scene types (sky, urban, forest, mountain), three viewpoints (top-down, side-view, bottom-up), and three flight patterns (pursuit, evasion, hovering), spanning day to night.

\noindent\textbf{Image alignment.}
Temporal alignment is enforced with hardware timestamps, and pairs exceeding 20\,ms are discarded; spatial alignment combines camera calibration with ECC refinement~\citep{ECC}, reducing the mean RGB--IR box-center offset from 7.9$\pm$3.9\,px to 3.1$\pm$1.7\,px. The original resolutions are 2000$\times$1500 (RGB) and 640$\times$512 (IR); all pairs are resized to 640$\times$512 for cross-modal consistency.

\noindent\textbf{Annotation and split.}
Each pair is manually annotated with axis-aligned boxes and verified across both modalities with frame-level quality control. The pairs are randomly split into a training set of 7,841 pairs (70\%) and a test set of 3,362 pairs (30\%).
The dataset, the fixed split, and our code will be publicly released upon acceptance under a research-only license (Section~\ref{sec:ethics}).

\subsection{Statistics}
\label{subsec:uav2uav_stats}

\begin{figure}[!htbp]
    \centering
    \begin{subfigure}[t]{0.24\textwidth}
        \centering
        \includegraphics[width=\textwidth]{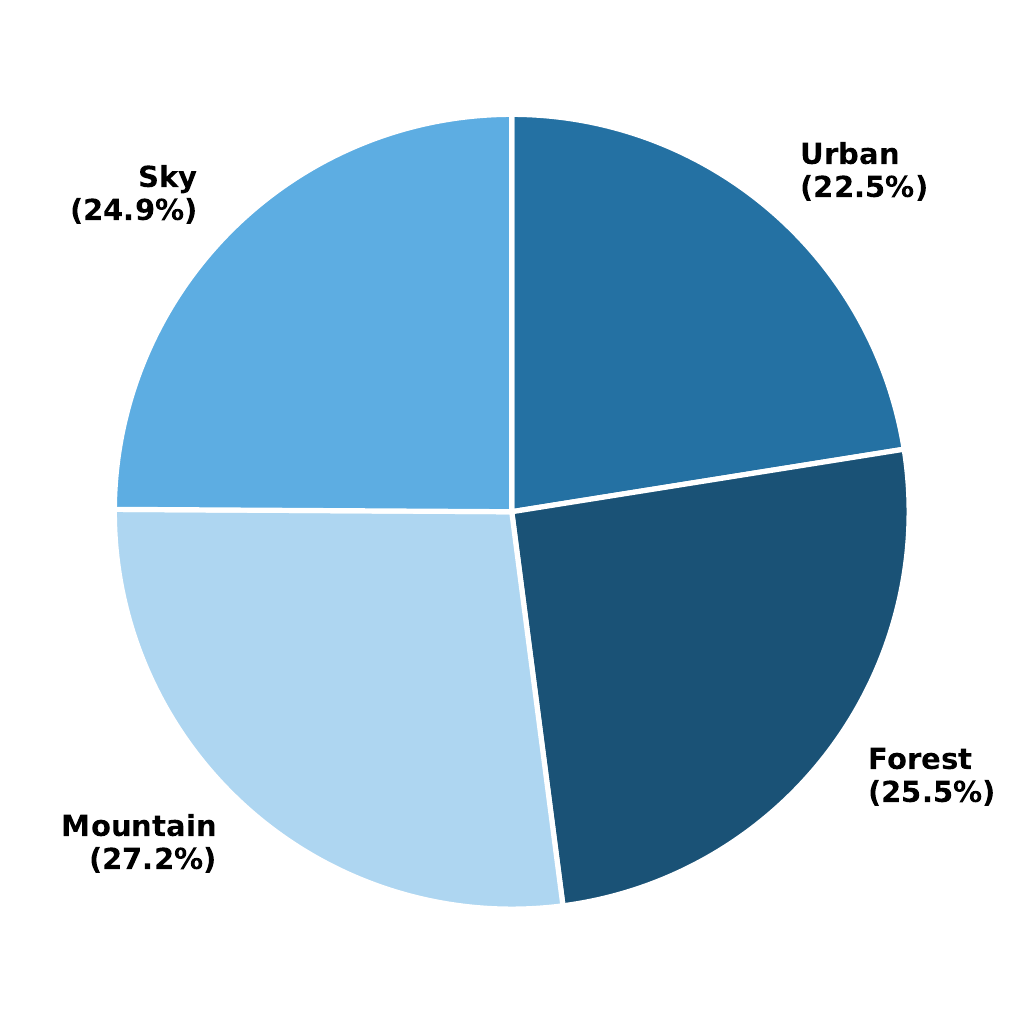}
        \caption{Scene}
    \end{subfigure}
    \hfill
    \begin{subfigure}[t]{0.24\textwidth}
        \centering
        \includegraphics[width=\textwidth]{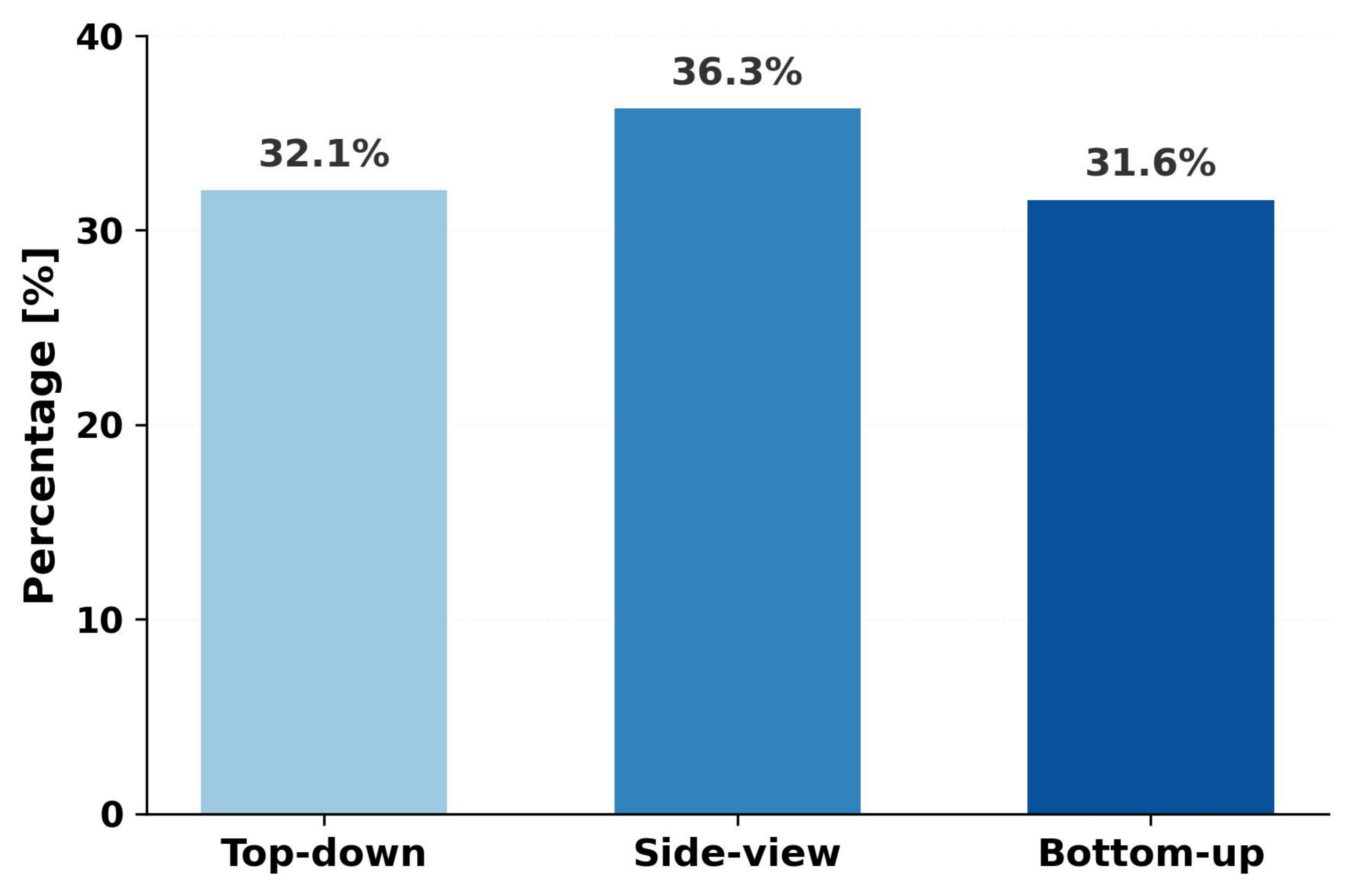}
        \caption{Viewpoint}
    \end{subfigure}
    \hfill
    \begin{subfigure}[t]{0.24\textwidth}
        \centering
        \includegraphics[width=\textwidth]{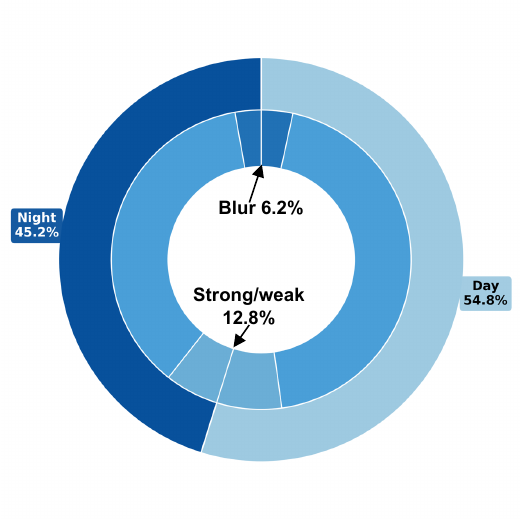}
        \caption{Illumination}
    \end{subfigure}
    \hfill
    \begin{subfigure}[t]{0.24\textwidth}
        \centering
        \includegraphics[width=\textwidth]{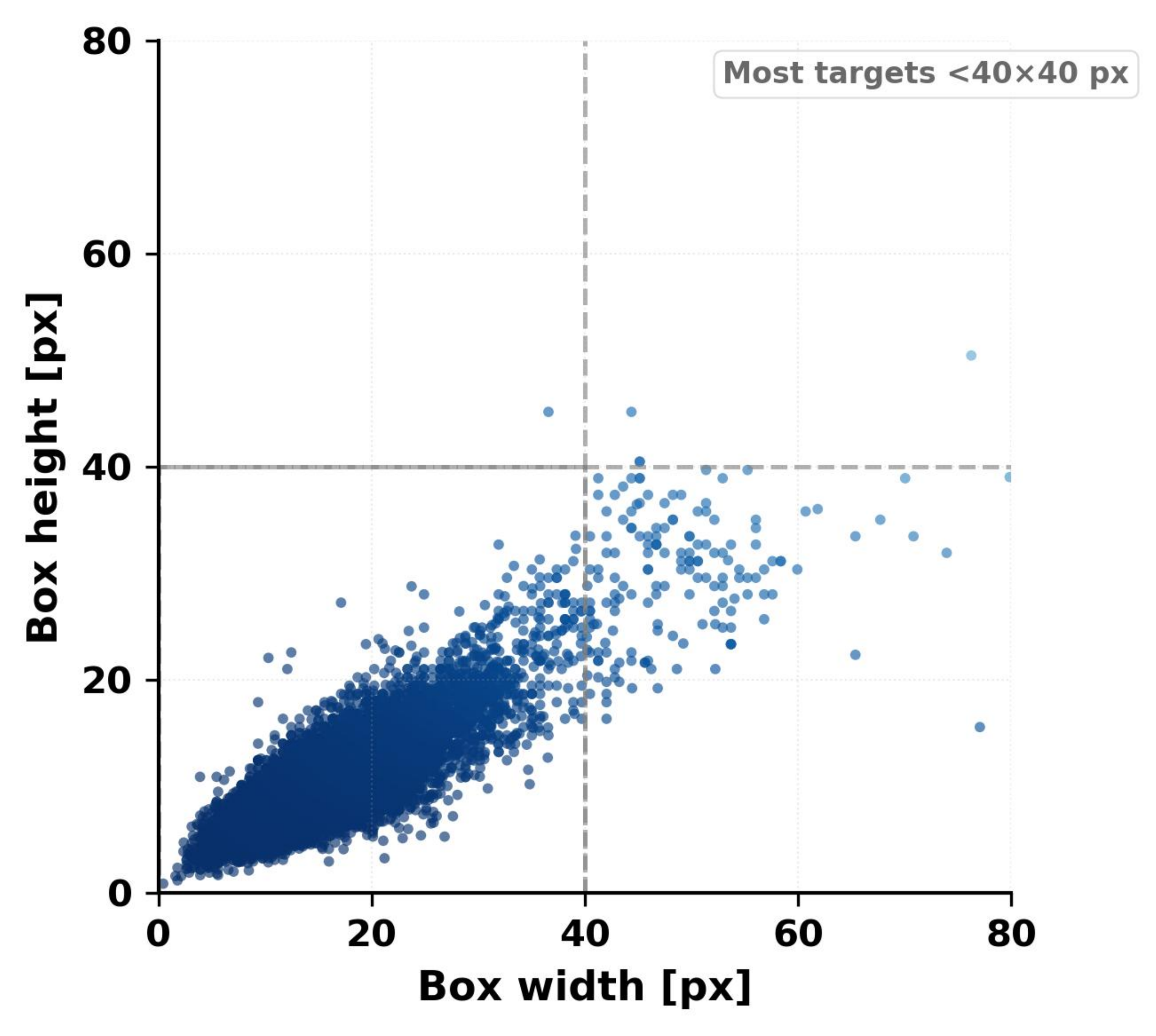}
        \caption{BBox size}
    \end{subfigure}
    \caption{Statistical distributions of the UAV2UAV benchmark: (a) scene categories, (b) viewpoint variation, (c) illumination distribution, and (d) bounding-box size.}
    \label{fig:dataset_overview}
\end{figure}

UAV2UAV comprises \textbf{11,203} aligned RGB--IR pairs from \textbf{130} flight sequences, and each pair contains one visible flying target, forming a focused benchmark for multimodal small-object detection. Fig.~\ref{fig:dataset_overview} shows the per-attribute distributions.

\noindent\textbf{Scenes.} Four background categories (\textit{sky, urban, forest,} and \textit{mountain}) each account for approximately 20--30\% of the pairs, spanning open-sky backgrounds, structured urban layouts, and complex natural terrain.

\noindent\textbf{Viewpoints and trajectories.} Three observation angles are covered, \textit{top-down} (32.1\%), \textit{side-view} (36.3\%), and \textit{bottom-up} (31.6\%), under three flight patterns (\textit{pursuit}, \textit{evasion}, \textit{hovering}) that vary the relative position, viewing geometry, and background between the observer and the target.

\noindent\textbf{Illumination and scale.} The data span the complete day--night cycle, including \textit{day}, \textit{dusk}, and \textit{night}, as well as strong exposure and low-light degradation. All targets occupy less than 5\% of the image area.

\subsection{Comparison with Existing Datasets}

\begin{table}[!htbp]
\centering
\caption{Comparison of representative UAV-related and RGB--IR detection datasets.}
\label{tab:dataset_comparison}
\small
\setlength{\tabcolsep}{4pt}
\renewcommand{\arraystretch}{1.05}
\resizebox{\textwidth}{!}{%
\begin{tabular}{lccccc}
\toprule
\textbf{Dataset} & \textbf{Modality} & \textbf{Scenario} & \textbf{Target} & \textbf{Platform} & \textbf{Scale} \\
\midrule
Det-Fly~\citep{Det-Fly} & RGB & Air-to-Air & UAV & UAV & $\sim$8K images \\
LLVIP~\citep{LLVIP} & RGB--IR & Ground-to-Ground & Pedestrian & Ground camera & $\sim$15K pairs \\
FLIR~\citep{FLIR} & RGB--IR & Ground-to-Ground & Pedestrian / vehicle & Vehicle & $\sim$14K pairs \\
VEDAI~\citep{vedai} & RGB--NIR & Air-to-Ground & Vehicle & Aerial imagery & $\sim$1.2K images \\
DroneVehicle~\citep{DroneVehicle} & RGB--IR & Air-to-Ground & Vehicle & UAV & $\sim$28K pairs \\
ATR-UMOD~\citep{chen2025fusionmeetsdiverseconditions} & RGB--IR & Air-to-Ground & Vehicle & UAV & $\sim$20K pairs \\
Drone-detection~\citep{Svanstr_m_2021} & RGB--IR--Audio & Ground-to-Air & UAV / Bird / Plane & Ground camera & 650 videos + 90 audio clips \\
MMFW-UAV~\citep{MMFW-UAV} & RGB--IR & Air-to-Air (fixed-wing) & UAV & Fixed-wing UAV & $\sim$9K pairs \\
UAV RGB/IR Dataset~\citep{tavaris2025multi} & RGB--IR & Ground/Air-to-Air & UAV & Ground camera + UAV & $\sim$5.5K images \\
\textbf{UAV2UAV (Ours)} & \textbf{RGB--IR} & \textbf{Air-to-Air (multi-rotor)} & \textbf{UAV} & \textbf{Multi-rotor UAV} & \textbf{$\sim$11.2K pairs} \\
\bottomrule
\end{tabular}%
}
\end{table}

Table~\ref{tab:dataset_comparison} compares UAV2UAV with representative benchmarks. The closest prior, MMFW-UAV~\citep{MMFW-UAV}, offers air-to-air RGB--IR data but is restricted to fixed-wing platforms under simple conditions; Det-Fly~\citep{Det-Fly} is air-to-air but visible-only; and the RGB--IR UAV collection of \citet{tavaris2025multi} is smaller and not geometrically aligned. This leaves UAV2UAV as the first large-scale, geometrically aligned RGB--IR air-to-air benchmark for multi-rotor detection.

\section{Methods}
\label{sec:methods}

\begin{figure}[!htbp]
    \centering
    \includegraphics[width=\textwidth]{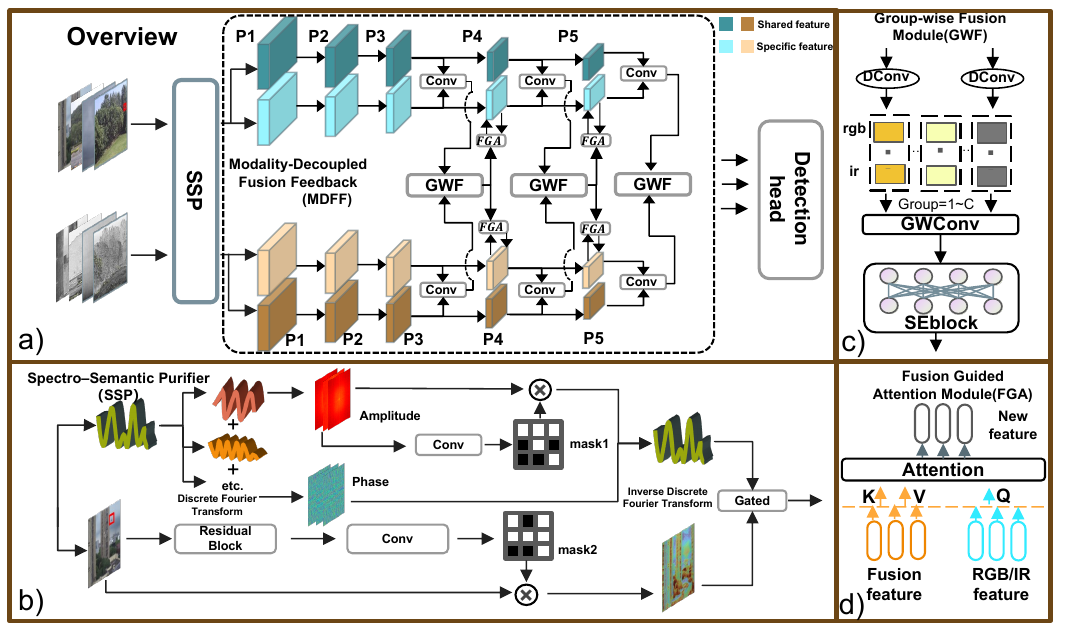}
    \caption{Overall architecture of FuseBack: (a) full framework, where SSP purifies both modalities and MDFF performs decoupled fusion with FGA feedback; (b) Spectro-Semantic Purifier; (c) Group-wise Fusion; (d) Feedback-Guided Aggregation.}
    \label{fig:structure}
\end{figure}

\subsection{Overview}
As shown in Fig.~\ref{fig:structure}(a), FuseBack uses fused representations to progressively refine modality-specific features. Paired RGB--IR images are first purified by \textbf{SSP}, and then processed by \textbf{MDFF} for adaptive fusion and feature refinement.
The fusion-to-encoder feedback (Feedback-Guided Aggregation, FGA) is the core contribution; SSP and the shared--specific decoupling are supporting mechanisms that keep the fed-back semantics clean and unambiguous.

\subsection{Spectro-Semantic Purifier (SSP)}
Both modalities carry global noise patterns (thermal bloom in IR, sensor noise in low-light RGB) and local background clutter. CNNs extract local semantics well, but their limited receptive fields make spatial-only global denoising computationally prohibitive. The Spectro-Semantic Purifier (SSP) therefore employs a complementary dual-branch architecture (Fig.~\ref{fig:structure}(b)): a frequency branch that filters global noise in the spectral domain, and a semantic branch that suppresses local clutter and highlights fine-grained target regions.

\noindent\textbf{Frequency-domain purification.}
Such global noise is more separable in the frequency domain than in the spatial domain; motivated by the effectiveness of frequency-domain processing in recognition and RGB--IR fusion~\citep{qin2021fcanet, rsdet}, the frequency branch learns a content-adaptive spectral filter.

\begin{figure}[!htbp]
\centering
\begin{subfigure}[t]{0.38\textwidth}
    \centering
    \includegraphics[width=\linewidth]{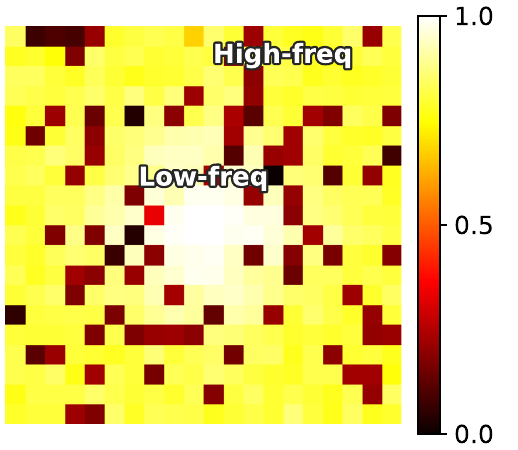}
    \caption{Frequency mask $M^{\mathrm{fre}}$}
    \label{fig:freq_mask}
\end{subfigure}
\hspace{0.04\textwidth}
\begin{subfigure}[t]{0.44\textwidth}
    \centering
    \includegraphics[width=\linewidth]{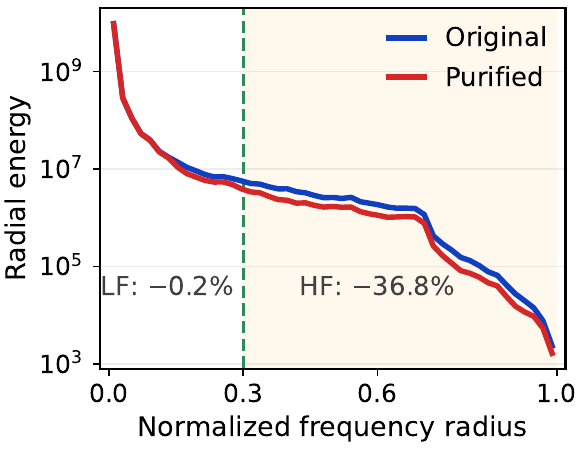}
   \caption{Radial energy distribution}
    \label{fig:freq_energy}
\end{subfigure}
 \caption{Frequency purification in SSP: the learned adaptive mask reduces high-frequency energy by 36.8\% with only 0.2\% change in low-frequency energy.}
\label{fig:purification_vis}
\end{figure}

Formally, given paired raw inputs $I_{\mathrm{rgb}}\in\mathbb{R}^{H\times W\times 3}$ and $I_{\mathrm{ir}}\in\mathbb{R}^{H\times W\times 1}$, each modality $x\in\{\mathrm{rgb},\mathrm{ir}\}$ is transformed into the frequency domain by the Discrete Fourier Transform (DFT)~\citep{oppenheimDTSP}, and a learnable spectral mask is predicted from the amplitude spectrum:
\begin{equation}
\mathcal{F}_x(u,v)=\operatorname{DFT}(I_x),\qquad
M_x^{\mathrm{fre}}(u,v)=\sigma\!\big(\operatorname{Conv}(|\mathcal{F}_x(u,v)|)\big),
\end{equation}
where $\sigma(\cdot)$ denotes sigmoid normalization and $M_x^{\mathrm{fre}}$ matches the frequency resolution of $\mathcal{F}_x$.
The mask is applied by element-wise multiplication in the frequency domain, and the filtered image is reconstructed with an inverse DFT:
\begin{equation}
I_x^{\mathrm{fre}} = \operatorname{IDFT}\big(\mathcal{F}_x(u,v)\odot M_x^{\mathrm{fre}}(u,v)\big).
\end{equation}
Fig.~\ref{fig:purification_vis} confirms strong high-frequency suppression with minimal impact on low-frequency structure. Because frequency filtering is biased toward global regularities, a semantic branch models localized, spatially entangled cues.

\noindent\textbf{Semantic-domain purification.}
Complementary to the frequency branch, the semantic branch emphasizes fine-grained regions via a learnable importance mask that is smoothed with a fixed Gaussian-like kernel $G$ to prevent fragmented responses and enforce local consistency:
\begin{equation}
I_x^{\mathrm{sem}} = I_x\odot \big(G \ast \sigma\!\big(\operatorname{Conv}(\operatorname{ResBlocks}(I_x))\big)\big),
\end{equation}
where $\ast$ denotes convolution with the fixed kernel.

\noindent\textbf{Channel-wise adaptive fusion.}
The two purified images are encoded by a lightweight shared encoder $E(\cdot)$, giving $F_x^{\mathrm{fre}} = E(I_x^{\mathrm{fre}})$ and $F_x^{\mathrm{sem}} = E(I_x^{\mathrm{sem}})$, and are adaptively integrated by channel-wise gating:
\begin{equation}
\alpha_x = \sigma\!\big(W[\,F_x^{\mathrm{fre}}, F_x^{\mathrm{sem}}\,]\big),\qquad
F_x^{\mathrm{out}} = \alpha_x \odot F_x^{\mathrm{fre}} + (1-\alpha_x) \odot F_x^{\mathrm{sem}},
\end{equation}
where $W$ is a two-layer MLP after global average pooling. The purified features $F_x^{\mathrm{out}}$ enter \textbf{MDFF} as the level-1 ($C_1$) input for shared--specific decoupling and fusion.

\subsection{Modality-Decoupled Fusion Feedback (MDFF)}
MDFF supports reliable fusion-to-encoder feedback by first decoupling shared and specific representations, and then performing adaptive fusion and refinement.

\noindent\textbf{Shared--specific representation.}
To avoid the semantic ambiguity caused by modality heterogeneity during fusion feedback, MDFF decouples each representation into a shared branch (modality-invariant semantics, extracted with shared weights) and a specific branch (modality-unique cues such as RGB texture or IR heat contrast).
During feature extraction, both branches form a five-level hierarchy $C_{1\text{--}5}$:
\begin{equation}
F_{x,i}^{\mathrm{sha}} = E_{i}^{\mathrm{sha}}\!\left(F_{x,i-1}^{\mathrm{sha}}\right), \quad
F_{x,i}^{\mathrm{spe}} = E_{x,i}^{\mathrm{spe}}\!\left(F_{x,i-1}^{\mathrm{spe}}\right),\quad
i=2,\dots,5,\;\; x\in\{\mathrm{rgb},\mathrm{ir}\}.
\end{equation}
We conduct fusion at pyramid levels $3$--$5$ by default, with feedback applied at $\ell\in\{3,4\}$.

\noindent\textbf{Group-wise Fusion (GWF).}
At each level, the model performs adaptive multimodal fusion while maintaining structural independence (Fig.~\ref{fig:structure}(c)). Within each modality, the stable modality-shared context is injected into the modality-specific pathway via a lightweight residual projection:
\begin{equation}
F_x^{\mathrm{cmp}} = F_x^{\mathrm{spe}} + \operatorname{Conv}\!\big([\,F_x^{\mathrm{sha}},\, F_x^{\mathrm{spe}}\,]\big),\quad
x \in \{\mathrm{rgb},\, \mathrm{ir}\},
\end{equation}
where $[\,\cdot,\,\cdot\,]$ denotes channel-wise concatenation.
Considering the residual geometric misalignment between modalities, the enhanced RGB and IR features are spatially aligned using deformable convolution (DConv)~\citep{zhu2019deformable}:
\begin{equation}
\tilde{F}_x = \operatorname{DConv}(F_x^{\mathrm{cmp}}),\quad x \in \{\mathrm{rgb}, \mathrm{ir}\}.
\end{equation}
The aligned features $\tilde{F}_x$ are then grouped by corresponding RGB--IR channel pairs and fed into a group-wise convolution (GWConv) to model cross-modal correlations:
\begin{equation}
F_{\mathrm{gw}}
= \operatorname{GWConv}\!\big(\tilde{F}_{\mathrm{rgb}},\tilde{F}_{\mathrm{ir}}\big)
= \operatorname{Concat}_{c=1}^{C_{\text{ch}}}\,
\operatorname{ReLU}\!\Big(
\operatorname{BN}\!\big(
\operatorname{Conv}\big([\tilde{F}_{\mathrm{rgb}}^{(c)},\tilde{F}_{\mathrm{ir}}^{(c)}]\big)
\big)\Big),
\end{equation}
where $C_{\text{ch}}$ denotes the channel count. Since GWConv focuses on local, fine-grained correlations within grouped RGB--IR channel pairs, we further introduce a squeeze-and-excitation (SE) block~\citep{hu2018senet} to model global channel dependencies and emphasize holistic cross-modal importance, producing the fused representation
\begin{equation}
F_{\text{fused}} = \operatorname{SE}(F_{\mathrm{gw}}).
\end{equation}

\noindent\textbf{Feedback-Guided Aggregation (FGA).}
FGA is the key feedback mechanism (Fig.~\ref{fig:structure}(d)). Instead of using fused representations only for downstream detection, it feeds fused semantics back as top-down corrective guidance to refine modality-specific features for the next level. Concretely, at each fusion level $\ell$ the specific-branch feature $F_{x,\ell}\!\equiv\!F^{\mathrm{spe}}_{x,\ell}$ serves as the query and the fused representation of the same level provides the key and value:
\begin{equation}
A_{x,\ell} = \operatorname{Attn}\!\big(F_{x,\ell},\, F_{\mathrm{fused},\ell}\big),
\quad x \in \{\mathrm{rgb}, \mathrm{ir}\}.
\end{equation}
Here, $F_{x,\ell}$ acts as the query to preserve modality-specific focus, and $F_{\mathrm{fused},\ell}$ provides the key and value to inject cross-modal context.
The attention-enhanced features are integrated through a residual feedback update:
\begin{equation}
\hat{F}_{x,\ell} = F_{x,\ell} + \sigma(\delta)\cdot A_{x,\ell},
\quad x \in \{\mathrm{rgb}, \mathrm{ir}\},
\end{equation}
where $\sigma(\delta)$ is a learnable scalar gate (one per level and modality) controlling feedback strength, followed by a feed-forward sublayer with layer normalization. $\hat{F}_{x,\ell}$ then replaces $F^{\mathrm{spe}}_{x,\ell}$ as the input to the level-$(\ell{+}1)$ \emph{specific-branch} encoder, while the shared branch proceeds from its unrefined input, so the fused semantics of level $\ell$ guide the modality-specific feature extraction of level $\ell{+}1$ without perturbing the DAO-aligned shared pathway. FGA is applied at $\ell\in\{3,4\}$; at $\ell{=}5$, feedback is omitted as there is no following encoder stage.

\noindent\textbf{Relation to cross-attention and recursive feedback.}
FGA is \emph{not} lateral, same-level cross-attention. Lateral designs let same-level, unfused modality features attend to each other and treat fusion as the endpoint; the exchange therefore happens before fusion has weighed the two modalities against each other, so what crosses over is unarbitrated raw evidence rather than a consensus. FGA starts from the opposite premise and differs in three respects.
\emph{Direction}: guidance flows top-down across levels rather than laterally within a level.
\emph{Operand}: the key/value is the fused consensus rather than the other raw modality, and the query it rewrites is a single-modality encoder feature whose refined version feeds the next level.
\emph{Purpose}: the goal is to guide the next level's feature extraction with high-level fused semantics, not to mix complementary cues within one level.
FGA also differs from recursive unimodal feedback such as DetectoRS~\citep{qiao2021detectors} or Feedback Networks~\citep{zamir2017feedback}: it adds no second backbone pass or unrolled iteration, and the signal it feeds back is a cross-modal quantity that neither encoder computes on its own. Fusion thus doubles as a guidance signal that improves the very encoders that produced it.

\subsection{Loss Functions}
We optimize a total objective composed of a standard detection loss and our distribution alignment loss (DAO):
\begin{equation}
\label{eq:loss_total}
\mathcal{L}
=\underbrace{\mathcal{L}_{\mathrm{cls}}^{\mathrm{focal}}+\mathcal{L}_{\mathrm{box}}^{\mathrm{GIoU}}}_{\mathcal{L}_{\mathrm{det}}}
+\lambda_{\mathrm{dao}}\mathcal{L}_{\mathrm{dao}},
\qquad
\mathcal{L}_{\mathrm{dao}}
=\sum_{\ell\in\{3,4,5\}}\;\sum_{j=1}^{|\mathcal{D}|}\;\sum_{i<k}
\left\|\mathbf{r}_{j,\ell}^{(i)}-\mathbf{r}_{j,\ell}^{(k)}\right\|_{2},
\end{equation}
where $\mathbf{r}_{j,\ell}^{(i)}\in\mathbb{R}^{C_\ell}$ is the globally average-pooled shared-branch feature $F^{\mathrm{sha}}_{i,\ell}$ of modality $i\in\{\mathrm{rgb},\mathrm{ir}\}$ for sample $j$, $|\mathcal{D}|$ is the mini-batch size, and the $\ell_2$ norm is taken over channels.
DAO aligns cross-modal semantics \emph{without} collapsing modality-specific cues for a structural reason: the loss acts only on the shared-branch outputs, so the modality-specific encoders receive no alignment gradient and are driven solely by the detection loss. Consistently, the decoupled design with shared-branch alignment outperforms both the unified branch and the decoupled model without DAO (Table~\ref{tab:decoupling_analysis}). We set $\lambda_{\mathrm{dao}}=0.05$ by ablation (Fig.~\ref{fig:lambda_ablation}).

\section{Experiments}
\label{sec:experiment}

We conduct experiments on three RGB--IR benchmarks: the ground-level \textbf{LLVIP} (pedestrian) and \textbf{FLIR} datasets, and the aerial \textbf{UAV2UAV} (multi-rotor UAV) benchmark, comparing against representative CNN-, Transformer-, and Mamba-based RGB--IR detectors.
FuseBack is deliberately a \emph{general} RGB--IR detector rather than an air-to-air-specific model, and UAV2UAV is a deliberately hard benchmark: the two couple through difficulty rather than dataset-specific priors.

\subsection{Datasets and Metrics}
We evaluate on \textbf{FLIR} (the aligned subset; day/night scenes; 4,129 training and 1,013 testing pairs), \textbf{LLVIP} (12,025 training and 3,463 testing pairs), and \textbf{UAV2UAV} (7,841 training and 3,362 testing pairs; Section~\ref{subsec:uav2uav_construction}). We report mAP@50 and mAP@50:95 under the standard YOLOv5 evaluation protocol. Results of FuseBack (both backbones) and of the re-trained DEYOLO and Super-YOLO on UAV2UAV are reported as mean$\pm$std over three random seeds. On LLVIP and FLIR, most competing entries are published numbers under their original protocols; our controlled conclusions therefore rest on UAV2UAV (unified re-training), the ablations, and the cross-architecture study.

\subsection{Implementation Details}
\label{sec:details}

Our implementations are built on YOLOv5~\citep{yolov5} and YOLOv8~\citep{yolov8}, and all experiments are conducted on NVIDIA A100 GPUs. We adopt the \texttt{yolov5l} configuration with an input resolution of $640\times640$ and train for 100 epochs using SGD with a momentum of 0.937 and a weight decay of $5\times10^{-4}$. The initial learning rate is 0.01 and decays linearly to 1\% of its initial value. The batch size is 4, and the warm-up stage lasts 3 epochs with a starting momentum of 0.8. Data augmentation includes random scaling, translation, color jitter (hue/saturation/value), and horizontal flipping. The backbone layers are \textit{not} frozen during training. Main results of FuseBack (both backbones) and of the re-trained DEYOLO and Super-YOLO on UAV2UAV are averaged over three random seeds; the remaining experiments use a fixed random seed. The YOLOv8l variant follows the identical training protocol (input resolution, schedule, optimizer, and augmentation), differing only in the detector architecture; it is evaluated only in the main comparison tables, and all ablations and analyses use the YOLOv5l backbone. Table~\ref{tab:model-config} summarizes the training configurations of FuseBack and all re-trained baselines on UAV2UAV.

\begin{table}[!htbp]
\centering
\caption{Training configurations of the RGB--IR object detection models re-trained on UAV2UAV. Settings are unified where applicable.}
\label{tab:model-config}
\small
\resizebox{\textwidth}{!}{%
\begin{tabular}{l|cccccc}
    \toprule
    \textbf{Model} & \textbf{Backbone} & \textbf{Optim.} & \textbf{Input Size} & \textbf{LR} & \textbf{Momentum} & \textbf{Weight Decay} \\
    \midrule
    \textbf{FuseBack (Ours)} & \textbf{CSPDarknet-53} & \textbf{SGD} & \textbf{640$\times$640} & \textbf{0.01} & \textbf{0.937} & \textbf{$5 \times 10^{-4}$} \\
    \midrule
    DEYOLO~\citep{Chen_2024}    & DarkNet-53 & SGD & 640$\times$640 & 0.01 & 0.937 & $5 \times 10^{-4}$ \\
    SFDFusion~\citep{Hu_2024}   & DarkNet-53 & SGD & 640$\times$640 & 0.01 & 0.937 & $5 \times 10^{-4}$ \\
    TarDAL~\citep{liu2022targetawaredualadversariallearning} & DarkNet-53 & SGD & 640$\times$640 & 0.01 & 0.937 & $5 \times 10^{-4}$ \\
    RSDet~\citep{rsdet}         & ResNet-50  & SGD & 640$\times$512 & 0.001& 0.9   & $1 \times 10^{-4}$ \\
    Efficient-RGB-T~\citep{Zhang2024rethinking} & ResNet-50 & SGD & 640$\times$512 & 0.01 & 0.9   & $1 \times 10^{-4}$ \\
    ICAFusion~\citep{ICAFusion} & CSPDarknet-53 & SGD & 640$\times$640 & 0.01 & 0.937 & $5 \times 10^{-4}$ \\
    SLBAF-Net~\citep{cheng2023slbaf} & CSPDarknet-53 & SGD & 640$\times$640 & 0.01 & 0.937 & $5 \times 10^{-4}$ \\
    CALNet~\citep{he2023multispectral} & DarkNet-53 & SGD & 640$\times$640 & 0.01 & 0.937 & $5 \times 10^{-4}$ \\
    Super-YOLO~\citep{superyolo} & Darknet-53 & SGD & 640$\times$640 & 0.01 & 0.937 & $5 \times 10^{-4}$ \\
    CFT~\citep{qingyun2022crossmodalityfusiontransformermultispectral} & CSPDarknet-53 & SGD & 640$\times$512 & 0.01 & 0.937 & $5 \times 10^{-4}$ \\
    CDC-YOLOFusion~\citep{wang2024cdc} & CSPDarknet-53 & SGD & 640$\times$640 & 0.01 & 0.937 & $5 \times 10^{-4}$ \\
    \bottomrule
    \end{tabular}%
}
\end{table}

\subsection{Comparison with State-of-the-Art Methods}

\begin{table}[!htbp]
\centering
\caption{Comparison on the LLVIP (left) and FLIR (right) datasets in mAP@50 and mAP@50:95 (\%). Most entries are published numbers under each method's original protocol; our results are averaged over three random seeds (mean$\pm$std). $^\dagger$Published numbers with a YOLOv8 backbone.}
\label{tab:llvip_flir}
\small
\setlength{\tabcolsep}{3pt}
\begin{subtable}[t]{0.49\textwidth}
\centering
\caption{LLVIP}
\label{tab:llvip_results}
\begin{adjustbox}{max width=\linewidth}
\begin{tabular}{lcc}
\toprule
\textbf{Methods} & \textbf{mAP@50} & \textbf{mAP@50:95} \\
\midrule
\multicolumn{3}{l}{\emph{IR-only}} \\
Faster R-CNN~\citep{ren2016fasterrcnnrealtimeobject} & 94.6 & 54.5 \\
Deformable DETR~\citep{zhu2020deformable} & 96.1 & 61.9 \\
YOLOv5l~\citep{yolov5} & 96.5 & 65.0 \\
\midrule
\multicolumn{3}{l}{\emph{RGB-only}} \\
Deformable DETR~\citep{zhu2020deformable} & 88.7 & 45.5 \\
Faster R-CNN~\citep{ren2016fasterrcnnrealtimeobject} & 87.0 & 45.7 \\
YOLOv5l~\citep{yolov5} & 90.8 & 52.7 \\
\midrule
\multicolumn{3}{l}{\emph{RGB--IR fusion}} \\
LenFusion~\citep{chen2024lenfusion} & 81.6 & 53.0 \\
CAMF~\citep{tang2023camf} & 89.0 & 55.6 \\
ProbEn~\citep{chen2022multimodal} & 93.4 & 51.5 \\
GAFF~\citep{zhang2021guided} & 94.0 & 60.2 \\
CSAA~\citep{Cao2023multimodal} & 94.3 & 59.2 \\
TarDAL~\citep{liu2022targetawaredualadversariallearning} & 94.5 & 63.3 \\
RSDet~\citep{rsdet} & 95.8 & 61.3 \\
UniRGB-IR~\citep{yuan2025unirgbir} & 96.1 & 63.2 \\
Fusion-Mamba~\citep{Dong-Fusion-Mamba-2024} & 96.8 & 62.8 \\
DEYOLO~\citep{Chen_2024} & 96.8 & 65.4 \\
CFT~\citep{qingyun2022crossmodalityfusiontransformermultispectral} & 97.5 & 63.6 \\
CALNet~\citep{he2023multispectral} & -- & 63.9 \\
WaveMamba (v5)~\citep{wavemamba} & 97.6 & 65.2 \\
LRAF-Net~\citep{LRAF} & 97.9 & 66.3 \\
WaveMamba$^\dagger$~\citep{wavemamba} & 98.3 & 66.0 \\
\midrule
\textbf{FuseBack (YOLOv5l)} & 97.9$\pm$0.11 & 67.2$\pm$0.27 \\
\textbf{FuseBack (YOLOv8l)} & \textbf{98.6$\pm$0.09} & \textbf{67.7$\pm$0.34} \\
\bottomrule
\end{tabular}
\end{adjustbox}
\end{subtable}\hfill
\begin{subtable}[t]{0.49\textwidth}
\centering
\caption{FLIR}
\label{tab:flir_results}
\begin{adjustbox}{max width=\linewidth}
\begin{tabular}{lcc}
\toprule
\textbf{Methods} & \textbf{mAP@50} & \textbf{mAP@50:95} \\
\midrule
\multicolumn{3}{l}{\emph{IR-only}} \\
Faster R-CNN~\citep{ren2016fasterrcnnrealtimeobject} & 75.8 & 37.6 \\
Deformable DETR~\citep{zhu2020deformable} & 76.6 & 39.8 \\
YOLOv5l~\citep{yolov5} & 78.4 & 42.2 \\
\midrule
\multicolumn{3}{l}{\emph{RGB-only}} \\
Faster R-CNN~\citep{ren2016fasterrcnnrealtimeobject} & 62.2 & 27.7 \\
YOLOv5l~\citep{yolov5} & 67.9 & 32.3 \\
Deformable DETR~\citep{zhu2020deformable} & 68.4 & 31.2 \\
\midrule
\multicolumn{3}{l}{\emph{RGB--IR fusion}} \\
GAFF~\citep{zhang2021guided} & 74.6 & 37.4 \\
ProbEn~\citep{chen2022multimodal} & 75.5 & 37.9 \\
CSAA~\citep{Cao2023multimodal} & 79.2 & 41.3 \\
ICAFusion~\citep{ICAFusion} & 79.2 & 41.4 \\
UniRGB-IR~\citep{yuan2025unirgbir} & 81.4 & 44.1 \\
CMX~\citep{zhang2023cmx} & 82.2 & 42.3 \\
RSDet~\citep{rsdet} & 83.9 & 43.8 \\
Fusion-Mamba~\citep{Dong-Fusion-Mamba-2024} & 84.3 & 44.4 \\
IGIANet$^\dagger$~\citep{igianet} & 85.0 & \textbf{49.4} \\
WaveMamba (v5)~\citep{wavemamba} & 85.8 & 47.5 \\
WaveMamba$^\dagger$~\citep{wavemamba} & 88.4 & 48.1 \\
\midrule
\textbf{FuseBack (YOLOv5l)} & 85.6$\pm$0.31 & 46.1$\pm$0.33 \\
\textbf{FuseBack (YOLOv8l)} & \textbf{88.7$\pm$0.34} & 48.4$\pm$0.29 \\
\bottomrule
\end{tabular}
\end{adjustbox}
\end{subtable}
\end{table}

\noindent\textbf{Results on LLVIP and FLIR.}
As shown in Table~\ref{tab:llvip_flir}, with the YOLOv5l backbone FuseBack reaches \textbf{97.9/67.2} mAP@50/mAP@50:95 on LLVIP and \textbf{85.6/46.1} on FLIR; instantiated on YOLOv8l under the same training protocol (Section~\ref{sec:details}), it reaches \textbf{98.6/67.7} and \textbf{88.7/48.4}.
To rule out backbone effects, we compare under matched backbones: FuseBack surpasses WaveMamba on LLVIP with both YOLOv5 and YOLOv8, and is on par with it on FLIR (88.7$\pm$0.34/48.4$\pm$0.29 vs.\ 88.4/48.1, within seed variance). On FLIR, the YOLOv5l model improves by $+1.3/+1.7$ over Fusion-Mamba, and the only metric on which a competitor remains ahead is IGIANet's mAP@50:95 (49.4, YOLOv8-based).
Across the complete comparisons, the leading LLVIP methods cluster tightly at mAP@50 and separate mainly at mAP@50:95, consistent with the saturation discussed in Section~\ref{sec:Related_Works}, while FLIR retains a wider spread, with fusion methods clearly ahead of the RGB-only and IR-only groups.

\begin{table}[!htbp]
\centering
\caption{Results on the UAV2UAV dataset. FuseBack, DEYOLO, and Super-YOLO are averaged over three random seeds (mean$\pm$std); the remaining entries are single runs under the same protocol.}
\label{tab:uav_results}
\small
\setlength{\tabcolsep}{6pt}
\begin{adjustbox}{max width=\linewidth}
\begin{tabular}{lcc}
\toprule
\textbf{Methods} & \textbf{mAP@50} & \textbf{mAP@50:95} \\
\midrule
\multicolumn{3}{l}{\emph{IR-only}} \\
Faster R-CNN~\citep{ren2016fasterrcnnrealtimeobject} & 83.1 & 38.7 \\
YOLOv5l~\citep{yolov5} & 85.2 & 41.0 \\
Deformable DETR~\citep{zhu2020deformable} & 87.0 & 42.2 \\
\midrule
\multicolumn{3}{l}{\emph{RGB-only}} \\
Faster R-CNN~\citep{ren2016fasterrcnnrealtimeobject} & 72.9 & 36.0 \\
YOLOv5l~\citep{yolov5} & 76.1 & 38.9 \\
Deformable DETR~\citep{zhu2020deformable} & 81.6 & 38.0 \\
\midrule
\multicolumn{3}{l}{\emph{RGB--IR fusion}} \\
TarDAL~\citep{liu2022targetawaredualadversariallearning} & 78.4 & 35.7 \\
SLBAF-Net~\citep{cheng2023slbaf} & 79.2 & 35.6 \\
SFDFusion~\citep{Hu_2024} & 82.0 & 40.4 \\
ICAFusion~\citep{ICAFusion} & 82.5 & 41.4 \\
RSDet~\citep{rsdet} & 84.9 & 38.6 \\
CALNet~\citep{he2023multispectral} & 85.9 & 42.9 \\
CFT~\citep{qingyun2022crossmodalityfusiontransformermultispectral} & 87.2 & 44.6 \\
CDC-YOLOFusion~\citep{wang2024cdc} & 88.0 & 45.0 \\
Efficient-RGB-T~\citep{Zhang2024rethinking} & 88.3 & 43.7 \\
DEYOLO~\citep{Chen_2024} & 90.1$\pm$0.43 & 47.9$\pm$0.36 \\
Super-YOLO~\citep{superyolo} & 90.9$\pm$0.37 & 39.8$\pm$0.54 \\
\midrule
\textbf{FuseBack (Ours, YOLOv5l)} & 93.4$\pm$0.32 & 49.7$\pm$0.37 \\
\textbf{FuseBack (Ours, YOLOv8l)} & \textbf{94.0$\pm$0.28} & \textbf{50.2$\pm$0.19} \\
\bottomrule
\end{tabular}
\end{adjustbox}
\end{table}

\begin{figure}[!htbp]
  \centering
  \includegraphics[width=\textwidth]{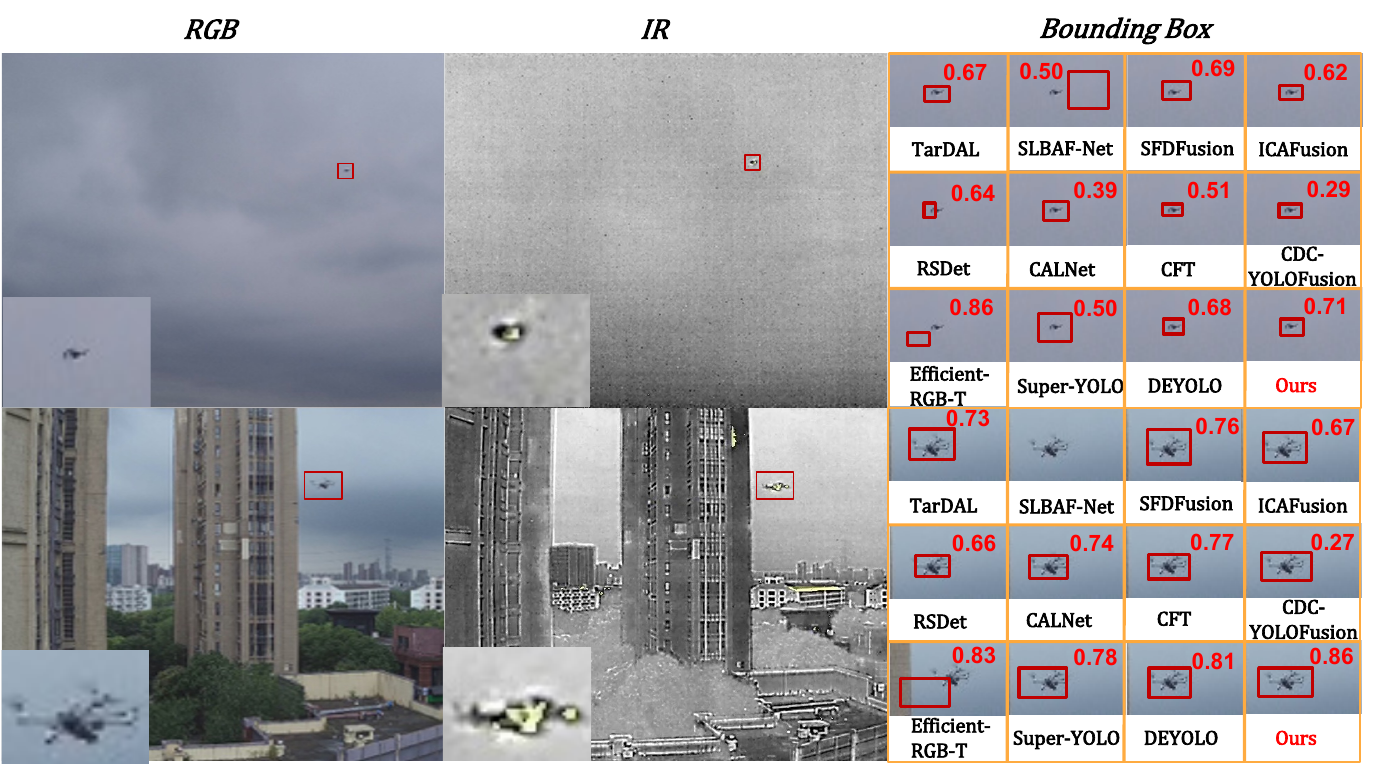}
  \caption{Qualitative results on UAV2UAV (top: sky scene; bottom: urban scene). Left: RGB and IR inputs with zoom-in insets; right: per-method detections with confidence scores (red boxes). FuseBack (bottom-right tile of each grid) gives tighter, better-centered boxes with consistently high confidence, while several baselines localize off-center or at markedly lower confidence.}
  \label{fig:uav2uav_vis}
\end{figure}

\noindent\textbf{Results on the UAV2UAV benchmark.}
Since UAV2UAV is newly introduced, all baselines are re-trained from scratch under a unified setting, with backbone capacity and input size aligned where possible (Table~\ref{tab:model-config}). Under this setting, FuseBack achieves \textbf{93.4/49.7} mAP@50/mAP@50:95 with the YOLOv5l backbone (Table~\ref{tab:uav_results}), a $+2.5$ mAP@50 margin over Super-YOLO and $+1.8$ mAP@50:95 over DEYOLO, the strongest competitors on the two metrics, with both margins exceeding $3\sigma$ across random seeds; the YOLOv8l variant further reaches \textbf{94.0/50.2}. WaveMamba and IGIANet are not open-sourced and are compared via their published numbers (Table~\ref{tab:llvip_flir}). These margins land where the design aims: near-uniform sky noise is handled by frequency purification, while tiny, low-contrast targets benefit from semantic purification and FGA feedback. Fig.~\ref{fig:uav2uav_vis} shows more accurate localization, with crisper boundaries and fewer off-center detections.

\subsection{Scenario-Specific Analysis}
\label{sec:scenario_analysis}

We analyze the behavior of FuseBack on UAV2UAV from two perspectives: \textit{illumination} (Bright vs.\ Dark) and \textit{scene type} (Sky, Urban, Forest, Mountain).

\begin{table}[!htbp]
\centering
\caption{Comparison of RGB--IR object detectors on the UAV2UAV dataset under different illumination conditions. Best results are \textbf{bold}, and second-best results are \underline{underlined}.}
\label{tab:performance_comparison}
\small
\setlength{\tabcolsep}{4mm}
\renewcommand{\arraystretch}{1.08}
\begin{adjustbox}{max width=\linewidth}
\begin{tabular}{l|cc|cc}
\toprule
\multirow{2}{*}{\textbf{Model}} & \multicolumn{2}{c|}{\textbf{Bright}} & \multicolumn{2}{c}{\textbf{Dark}} \\
\cmidrule(lr){2-3}\cmidrule(lr){4-5}
& \textbf{mAP@50} & \textbf{mAP@50:95} & \textbf{mAP@50} & \textbf{mAP@50:95} \\
\midrule
SLBAF-Net~\citep{cheng2023slbaf} & 83.4 & 38.5 & 72.5 & 25.4 \\
SFDFusion~\citep{Hu_2024} & 86.9 & 44.8 & 75.7 & \underline{41.7} \\
TarDAL~\citep{liu2022targetawaredualadversariallearning} & 87.2 & 42.9 & 69.2 & 28.6 \\
CFT~\citep{qingyun2022crossmodalityfusiontransformermultispectral} & 88.1 & 47.3 & 79.6 & 34.8 \\
CALNet~\citep{he2023multispectral} & 88.5 & 45.2 & 81.3 & 37.2 \\
RSDet~\citep{rsdet} & 89.8 & 42.9 & 74.2 & 24.3 \\
CDC-YOLOFusion~\citep{wang2024cdc} & 90.5 & 48.2 & 82.9 & 40.1 \\
Efficient-RGB-T~\citep{Zhang2024rethinking} & 91.3 & 46.2 & 82.3 & 36.7 \\
Super-YOLO~\citep{superyolo} & 92.3 & 46.5 & 81.1 & 39.4 \\
ICAFusion~\citep{ICAFusion} & 93.8 & 49.1 & 84.9 & 40.7 \\
DEYOLO~\citep{Chen_2024} & \underline{95.4} & \underline{53.0} & \underline{85.0} & \underline{41.7} \\
\midrule
\textbf{FuseBack (Ours)} & \textbf{96.1} & \textbf{55.4} & \textbf{90.3} & \textbf{47.3} \\
\bottomrule
\end{tabular}
\end{adjustbox}
\end{table}

\noindent\textbf{Illumination analysis.}
Under illumination-specific evaluation (Table~\ref{tab:performance_comparison}), FuseBack achieves the best performance on both the Bright and Dark subsets, reaching \textbf{96.1\%} and \textbf{90.3\%} mAP@50, respectively, and its margin grows on the harder Dark subset ($+5.3/+5.6$ over the second best). The Bright ranking does not carry over to Dark: several competitive detectors drop sharply (TarDAL $87.2\to69.2$, RSDet $89.8\to74.2$ mAP@50), whereas FuseBack shows the smallest Bright-to-Dark decline among all entries ($96.1\to90.3$), and its Dark margin over the runner-up ($+5.3$/$+5.6$) exceeds its Bright margin ($+0.7$/$+2.4$). This suggests that the design is particularly effective under low-light air-to-air conditions, where the RGB stream is least reliable and fused guidance matters most.

\begin{table}[!htbp]
\centering
\caption{Scene-wise performance of FuseBack on UAV2UAV.}
\label{tab:scene_analysis}
\small
\setlength{\tabcolsep}{3mm}
\renewcommand{\arraystretch}{1.2}
\begin{adjustbox}{max width=\linewidth}
\begin{tabular}{l|cccc}
\toprule
\textbf{Metric} & \textbf{Sky} & \textbf{Mountain} & \textbf{Forest} & \textbf{Urban} \\
\midrule
mAP@50    & 92.2 & 83.7 & 96.4 & 90.4 \\
mAP@50:95 & 49.2 & 40.1 & 58.8 & 47.5 \\
\bottomrule
\end{tabular}
\end{adjustbox}
\end{table}

\noindent\textbf{Per-scene analysis.}
Table~\ref{tab:scene_analysis} gives a descriptive scene-wise breakdown. \textit{Forest} achieves the highest performance (96.4\% mAP@50 / 58.8\% mAP@50:95), likely because vegetation provides strong thermal contrast against the UAV target. \textit{Sky} (92.2\%) also yields strong results due to relatively uncluttered backgrounds. \textit{Urban} (90.4\%) introduces heat sources and structural clutter, yet the model maintains solid performance. \textit{Mountain} is the most challenging subset (83.7\%), where complex terrain textures and variable thermal signatures increase both false positives and localization difficulty. The spread between the best (Forest) and worst (Mountain) subsets is wider under mAP@50:95 (18.7 points) than under mAP@50 (12.7 points), indicating that difficult terrain degrades localization quality even more than detection itself.

\subsection{Ablation Study}
\label{sec:ablation}

For controlled ablation, we adopt a shared--specific YOLOv5l backbone as the unified baseline and progressively add the proposed components; unless stated otherwise, \emph{all} ablations and analyses use this backbone, and YOLOv8l is evaluated only in the main comparison tables.

\begin{table}[!htbp]
\centering
\caption{Ablation study of the proposed components and feedback design on LLVIP and UAV2UAV (AP$_{50}$/AP$_{50:95}$ = mAP@50/mAP@50:95).}
\label{tab:ablation_llvip_uav2uav_single}
\small
\setlength{\tabcolsep}{4pt}
\renewcommand{\arraystretch}{1.08}
\begin{adjustbox}{max width=\linewidth}
\begin{tabular}{l|cc|cc}
\toprule
\textbf{Variant} &
\multicolumn{2}{c|}{\textbf{LLVIP}} &
\multicolumn{2}{c}{\textbf{UAV2UAV}} \\
\cmidrule(lr){2-3}\cmidrule(lr){4-5}
& \textbf{AP$_{50}$} & \textbf{AP$_{50:95}$} & \textbf{AP$_{50}$} & \textbf{AP$_{50:95}$} \\
\midrule
Baseline & 92.4 & 61.4 & 87.4 & 44.2 \\
+ GWF & 94.9 & 63.9 & 89.2 & 46.0 \\
+ SSP & 95.8 & 64.9 & 90.6 & 47.3 \\
+ Refine w/o Guidance & 96.4 & 65.3 & 91.5 & 47.9 \\
\textbf{+ FGA (Ours)} & \textbf{97.9} & \textbf{67.2} & \textbf{93.4} & \textbf{49.7} \\
\bottomrule
\end{tabular}
\end{adjustbox}
\end{table}

\noindent\textbf{Feedback mechanism.}
We introduce a \textbf{Refine w/o Fusion Guidance} variant, which keeps a refinement structure similar to \textbf{FGA} but replaces fused-semantic guidance with modality-internal information, testing whether FGA's gain comes from the fusion-guided feedback itself or simply from an extra refinement module.
As shown in Table~\ref{tab:ablation_llvip_uav2uav_single}, each component consistently improves performance on both LLVIP and UAV2UAV.
Guidance-free refinement adds only $+0.6/+0.9$ mAP@50 (LLVIP/UAV2UAV) over the GWF+SSP setting, whereas FGA adds $+2.1/+2.8$; the fusion guidance itself therefore contributes $+1.5/+1.9$.
The components are also synergistic rather than merely stacked: removing SSP from the full model costs $1.8$ mAP@50 on UAV2UAV (larger than the $+1.4$ SSP adds in the absence of FGA), and FGA's gain grows from $+2.4$ without SSP to $+2.8$ with SSP.

\begin{table}[!htbp]
\centering
\caption{Representation-level effect of the feedback: median target-to-background distinctiveness ratio $R_z$ of the modality-specific features entering FGA (pre) vs.\ the refined features it returns (post), over the full test sets ($n{=}3362$/$3463$). Win = fraction of images whose $R_z$ increases. \textbf{Bold}: the initially weaker modality of each dataset, which receives the largest gain.}
\label{tab:feedback_contrast}
\small
\setlength{\tabcolsep}{4pt}
\renewcommand{\arraystretch}{1.08}
\begin{adjustbox}{max width=\linewidth}
\begin{tabular}{l|cc|cc}
\toprule
\textbf{Feature} &
\multicolumn{2}{c|}{\textbf{UAV2UAV}} &
\multicolumn{2}{c}{\textbf{LLVIP}} \\
\cmidrule(lr){2-3}\cmidrule(lr){4-5}
& $R_z$ (pre$\to$post) & \textbf{Win} & $R_z$ (pre$\to$post) & \textbf{Win} \\
\midrule
$\ell_3$ RGB & $1.50\to1.62$ & 67.4\% & $\mathbf{1.33\to1.57}$ & \textbf{78.1\%} \\
$\ell_3$ IR  & $\mathbf{0.63\to0.88}$ & \textbf{77.8\%} & $1.70\to1.76$ & 58.6\% \\
$\ell_4$ RGB & $1.29\to1.36$ & 62.8\% & $1.16\to1.28$ & 65.7\% \\
$\ell_4$ IR  & $0.70\to0.81$ & 64.1\% & $1.41\to1.44$ & 60.9\% \\
\bottomrule
\end{tabular}
\end{adjustbox}
\end{table}

\noindent\textbf{Representation-level effect of the feedback.}
Beyond endpoint accuracy, we verify that the feedback improves the very representations it claims to refine. For every test image we compare the modality-specific features entering FGA with the refined features it returns, using a target-to-background distinctiveness ratio $R_z$: each channel is standardized over spatial positions, the channel-wise $\ell_2$ norm at each cell forms a distinctiveness map, and $R_z$ divides its mean over ground-truth target cells (dilated by one cell) by its mean over background cells. As Table~\ref{tab:feedback_contrast} shows, feedback raises the median $R_z$ in \emph{all eight} level--modality combinations on both datasets. Moreover, the gain concentrates on the modality whose features start weaker, namely IR on UAV2UAV ($0.63\to0.88$, improved on $77.8\%$ of images) and RGB on low-light LLVIP ($1.33\to1.57$, $78.1\%$), while the stronger modality moves least: the fused semantics act as corrective guidance that re-balances modality-specific encoding toward the side that needs it most.

\begin{table}[!htbp]
\centering
\caption{Effect of shared--specific decoupling and DAO on LLVIP and UAV2UAV.}
\label{tab:decoupling_analysis}
\small
\setlength{\tabcolsep}{4pt}
\renewcommand{\arraystretch}{1.08}
\begin{adjustbox}{max width=\linewidth}
\begin{tabular}{l|cc|cc}
\toprule
\textbf{Variant} &
\multicolumn{2}{c|}{\textbf{LLVIP}} &
\multicolumn{2}{c}{\textbf{UAV2UAV}} \\
\cmidrule(lr){2-3}\cmidrule(lr){4-5}
& \textbf{mAP@50} & \textbf{mAP@50:95} & \textbf{mAP@50} & \textbf{mAP@50:95} \\
\midrule
Unified Branch & 95.1 & 65.4 & 91.0 & 46.8 \\
Decoupled w/o DAO & 96.1 & 66.2 & 92.0 & 48.0 \\
\textbf{Decoupled + DAO (Ours)} & \textbf{97.9} & \textbf{67.2} & \textbf{93.4} & \textbf{49.7} \\
\bottomrule
\end{tabular}
\end{adjustbox}
\end{table}

\begin{figure}[!htbp]
    \centering
    \includegraphics[width=0.6\textwidth]{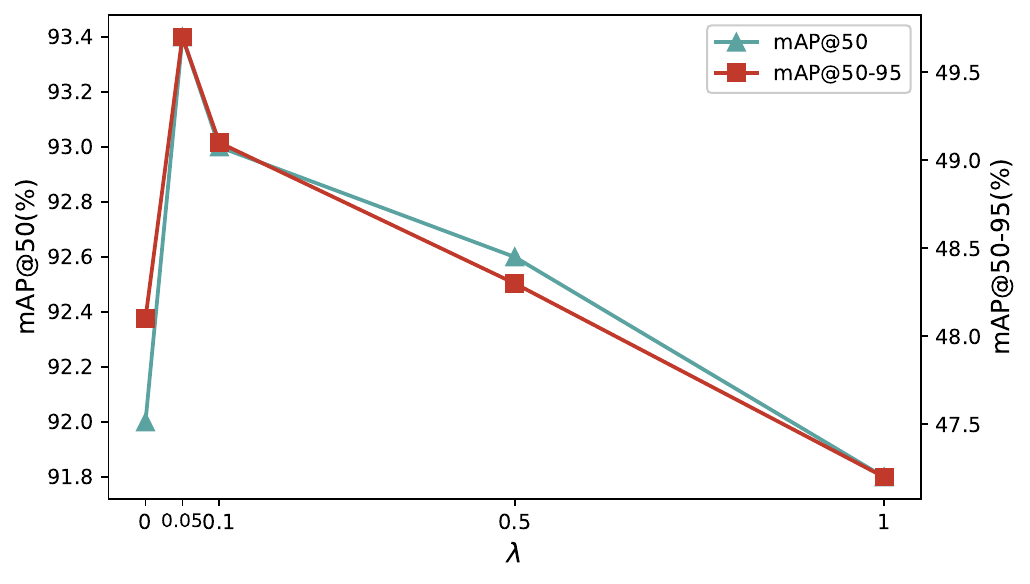}
    \caption{Effect of $\lambda_{\mathrm{dao}}$ on UAV2UAV.}
    \label{fig:lambda_ablation}
\end{figure}

\noindent\textbf{Shared--specific decoupling and DAO.}
Table~\ref{tab:decoupling_analysis} analyzes shared--specific decoupling in MDFF: replacing the decoupled design with a unified branch costs $2.8/2.4$ mAP@50 (LLVIP/UAV2UAV); decoupling alone recovers 1.0 point on each dataset, while DAO on the shared branch adds the larger gains, confirming that both components are necessary.
Varying $\lambda_{\mathrm{dao}} \in \{0, 0.05, 0.1, 0.5, 1.0\}$ (Fig.~\ref{fig:lambda_ablation}), both metrics peak at $\lambda_{\mathrm{dao}}=0.05$ (93.4/49.7); larger values interfere with optimization of the main detection objective, though the decline beyond the peak is gradual rather than abrupt, so the setting is not brittle.

\begin{table}[!htbp]
\centering
\small
\caption{Decomposition of SSP branches and leave-one-out analysis of GWF sub-components. Results are mAP@50/mAP@50:95.}
\label{tab:ssp_gwf_decomp}
\setlength{\tabcolsep}{4pt}
\renewcommand{\arraystretch}{1.08}
\begin{subtable}[t]{0.45\textwidth}
\centering
\caption{SSP decomposition.}
\label{tab:ssp_decomp}
\begin{adjustbox}{max width=\linewidth}
\begin{tabular}{lcc}
\toprule
\textbf{SSP} & \textbf{UAV2UAV} & \textbf{LLVIP} \\
\midrule
off & 91.6/48.1 & 96.2/65.7 \\
freq & 92.9/49.2 & 97.0/66.3 \\
sem & 92.6/48.8 & 97.1/66.5 \\
both & \textbf{93.4/49.7} & \textbf{97.9/67.2} \\
\bottomrule
\end{tabular}
\end{adjustbox}
\end{subtable}\hfill
\begin{subtable}[t]{0.45\textwidth}
\centering
\caption{GWF leave-one-out.}
\label{tab:gwf_loo}
\begin{adjustbox}{max width=\linewidth}
\begin{tabular}{lcc}
\toprule
\textbf{GWF} & \textbf{UAV2UAV} & \textbf{LLVIP} \\
\midrule
Full & \textbf{93.4/49.7} & \textbf{97.9/67.2} \\
$-$DConv & 92.5/48.7 & 97.1/66.2 \\
$-$pair & 92.7/49.0 & 97.3/66.6 \\
$-$SE & 93.0/49.3 & 97.6/66.9 \\
\bottomrule
\end{tabular}
\end{adjustbox}
\end{subtable}
\end{table}

\begin{table}[!htbp]
\centering
\small
\caption{SSP analysis on UAV2UAV. (a) Size-stratified COCO AP (@50:95, \%) of SSP variants; targets span only the COCO small/medium ranges (no large instances). (b) Parallel vs.\ sequential combination of the frequency and semantic masks.}
\label{tab:ssp_more}
\setlength{\tabcolsep}{4pt}
\renewcommand{\arraystretch}{1.08}
\begin{subtable}[t]{0.52\textwidth}
\centering
\caption{Size-stratified AP.}
\label{tab:ssp_size}
\begin{adjustbox}{max width=\linewidth}
\begin{tabular}{lccc}
\toprule
\textbf{SSP} & \textbf{mAP@50:95} & \textbf{AP$_s$} & \textbf{AP$_m$} \\
\midrule
off & 48.1 & 47.3 & 54.0 \\
freq & 49.2 & 48.4 & 55.1 \\
sem & 48.8 & 48.0 & 54.7 \\
\textbf{both} & \textbf{49.7} & \textbf{48.8} & \textbf{56.0} \\
\bottomrule
\end{tabular}
\end{adjustbox}
\end{subtable}\hfill
\begin{subtable}[t]{0.42\textwidth}
\centering
\caption{Mask combination.}
\label{tab:SSP_mask_strategy}
\begin{adjustbox}{max width=\linewidth}
\begin{tabular}{lcc}
\toprule
\textbf{Strategy} & \textbf{mAP@50} & \textbf{mAP@50:95} \\
\midrule
Sequential & 92.8 & 48.2 \\
\textbf{Parallel} & \textbf{93.4} & \textbf{49.7} \\
\bottomrule
\end{tabular}
\end{adjustbox}
\end{subtable}
\end{table}

\begin{figure}[!htbp]
\centering
\includegraphics[width=0.75\textwidth]{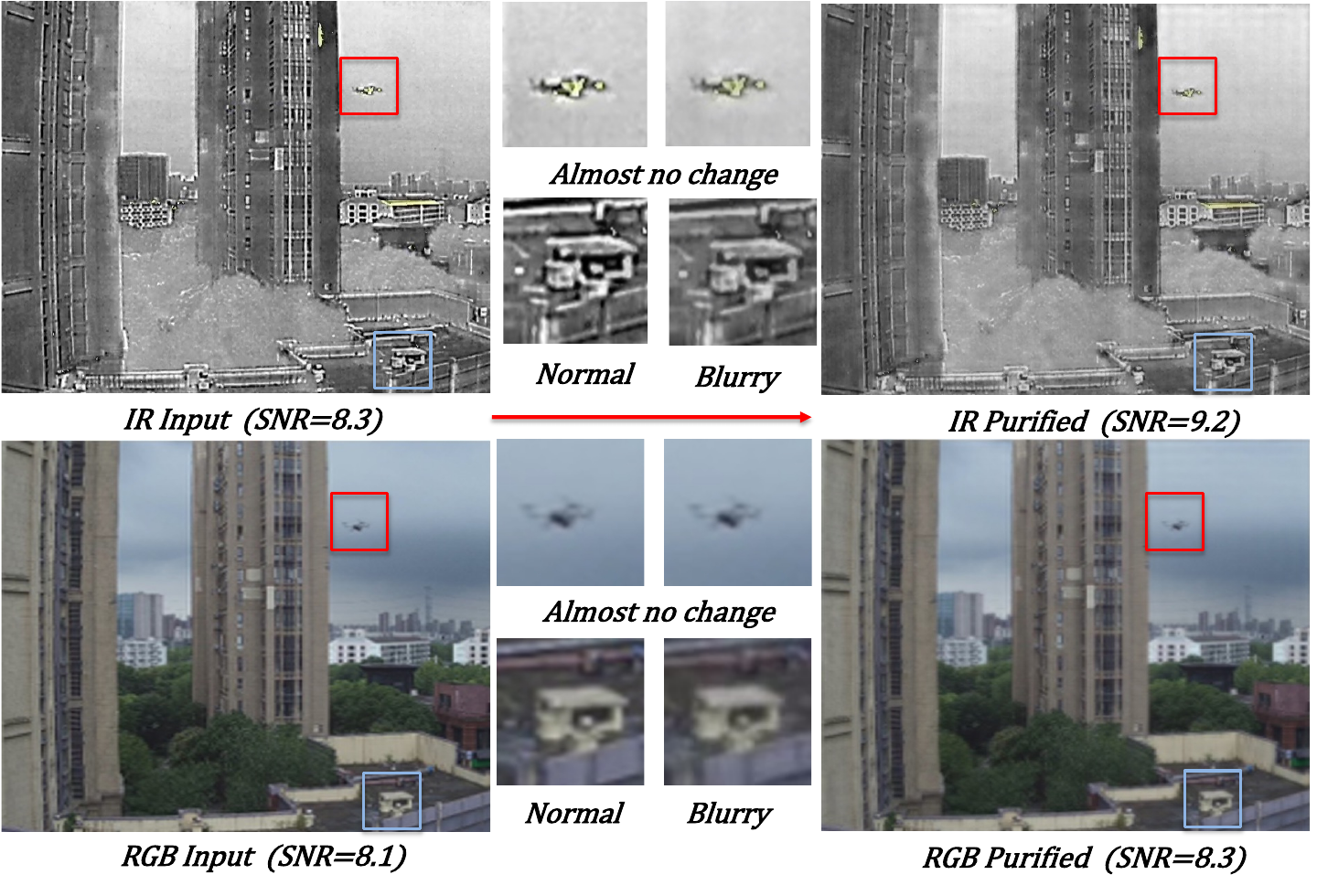}
\caption{Before vs.\ after SSP frequency purification (IR top, RGB bottom). Removed content concentrates in the background (blue box) while the target (red box) is nearly unchanged, as the magnified center insets show; SNR increases modestly (IR $8.3\to9.2$, RGB $8.1\to8.3$).}
\label{fig:ssp_before_after}
\end{figure}

\noindent\textbf{Decomposition of SSP.}
Decomposing SSP into its two branches shows that each alone improves over the no-SSP model (Table~\ref{tab:ssp_decomp}). Size-stratified evaluation (Table~\ref{tab:ssp_size}) further shows that the frequency branch improves both small- and medium-object AP (small: $47.3\to48.4$), so the suppressed content is background noise rather than small-target detail. Combining both branches performs best at both scales, and combining them in parallel outperforms a sequential cascade (93.4/49.7 vs.\ 92.8/48.2; Table~\ref{tab:SSP_mask_strategy}). A plausible reason is that the two masks are complementary views of the same input: in parallel, each branch filters independently and the channel gate arbitrates, whereas a sequential cascade lets the second mask operate on an already-filtered image, compounding any over-suppression. Fig.~\ref{fig:ssp_before_after} visualizes this background-focused removal.

\noindent\textbf{Decomposition of GWF.}
Within GWF, leave-one-out removal of the deformable alignment, group-wise pairing, or SE block degrades UAV2UAV mAP@50 by $0.9/0.7/0.4$ (LLVIP: $0.8/0.6/0.3$; Table~\ref{tab:gwf_loo}), so each sub-component contributes, with residual misalignment handling the largest share.

\subsection{Compatibility with Other Detector Architectures}
\label{sec:cross_arch}

\begin{table}[!htbp]
\centering
\caption{Comparison between the strongest unimodal baseline and FuseBack when integrated with different detector architectures on LLVIP and UAV2UAV.}
\label{tab:unimodal_vs_ours_detectors}
\small
\setlength{\tabcolsep}{4pt}
\renewcommand{\arraystretch}{1.08}
\begin{adjustbox}{max width=\linewidth}
\begin{tabular}{ll|cc|cc}
\toprule
\textbf{Dataset} & \textbf{Detector} &
\multicolumn{2}{c|}{\textbf{Best Unimodal}} &
\multicolumn{2}{c}{\textbf{Ours (FuseBack)}} \\
\cmidrule(lr){3-4}\cmidrule(lr){5-6}
 & & \textbf{mAP@50} & \textbf{mAP@50:95} & \textbf{mAP@50} & \textbf{mAP@50:95} \\
\midrule
\multirow{2}{*}{LLVIP}
& Faster R-CNN       & 94.6 & 54.5 & 95.7 & 56.4 \\
& Deformable DETR    & 96.1 & 61.9 & 97.0 & 63.2\\
\midrule
\multirow{2}{*}{UAV2UAV}
& Faster R-CNN       & 83.1 & 38.7 & 88.6 & 43.9 \\
& Deformable DETR    & 87.0 & 42.2 & 91.7 & 45.0 \\
\bottomrule
\end{tabular}
\end{adjustbox}
\end{table}

FuseBack provides detector-ready multimodal pyramid features and is therefore head-agnostic. Integrated with the two-stage Faster R-CNN~\citep{ren2016fasterrcnnrealtimeobject} and the transformer-based Deformable DETR~\citep{zhu2020deformable}, it consistently outperforms the strongest unimodal baselines on both LLVIP and UAV2UAV (Table~\ref{tab:unimodal_vs_ours_detectors}). The gains are consistently larger on UAV2UAV ($+5.5$/$+4.7$ mAP@50 for Faster R-CNN and Deformable DETR) than on LLVIP ($+1.1$/$+0.9$), mirroring the finding that fusion-guided feedback pays off most where single-modality evidence is weakest.

\subsection{Efficiency Analysis}
\label{sec:efficiency}

\begin{table}[!htbp]
\centering
\small
\caption{Comparison of model complexity. Models are sorted by parameter count.}
\label{tab:uav_detection_models_cost_gflops}
\setlength{\tabcolsep}{6pt}
\renewcommand{\arraystretch}{1.1}
\begin{adjustbox}{max width=\linewidth}
\begin{tabular}{lcc}
\toprule
\textbf{Model} & \textbf{GFLOPs} & \textbf{Params (M)} \\
\midrule
SLBAF-Net~\citep{cheng2023slbaf} & 30.7 & 1.1 \\
CFT~\citep{qingyun2022crossmodalityfusiontransformermultispectral} & 8.2 & 2.9 \\
Super-YOLO~\citep{superyolo} & 56.2 & 4.6 \\
DEYOLO~\citep{Chen_2024} & 38.3 & 6.0 \\
TarDAL~\citep{liu2022targetawaredualadversariallearning} & 90.2 & 7.5 \\
SFDFusion~\citep{Hu_2024} & 42.8 & 11.4 \\
ICAFusion~\citep{ICAFusion} & 91.5 & 75.5 \\
\midrule
\textbf{FuseBack (YOLOv8l)} & \textbf{241.2} & \textbf{130.1} \\
\textbf{FuseBack (YOLOv5l)} & \textbf{209.0} & \textbf{132.3} \\
\midrule
CDC-YOLOFusion~\citep{wang2024cdc} & 283.6 & 153.6 \\
RSDet~\citep{rsdet} & 206.0 & 182.0 \\
Efficient-RGB-T~\citep{Zhang2024rethinking} & 65.0 & 184.0 \\
CALNet~\citep{he2023multispectral} & 264.2 & 195.2 \\
\bottomrule
\end{tabular}
\end{adjustbox}
\end{table}

Despite its accuracy-oriented design, FuseBack remains edge-deployable: the YOLOv5l model runs at \textbf{21 FPS on a Jetson AGX Orin} and 26.6 FPS on an NVIDIA A100, at $640\times640$ input. As shown in Table~\ref{tab:uav_detection_models_cost_gflops}, the shared--specific decoupling and fusion-guided feedback together cost 209.0 GFLOPs and 132.3M parameters (YOLOv5l; 241.2 GFLOPs and 130.1M for YOLOv8l), yet the footprint remains moderate: fewer parameters than CALNet~\citep{he2023multispectral}, CDC-YOLOFusion~\citep{wang2024cdc}, and RSDet~\citep{rsdet}, all of which FuseBack also outperforms. Lightweight detectors such as SLBAF-Net, CFT, and DEYOLO are an order of magnitude smaller but trail FuseBack by $3.3$--$14.2$ mAP@50 on UAV2UAV (Table~\ref{tab:uav_results}).

\section{Limitations and Future Work}
\label{sec:limitations}

Several limitations remain. First, FuseBack is accuracy-oriented rather than lightweight (Section~\ref{sec:efficiency}); pruning, distillation into a compact student, or a lighter feedback path are natural directions for resource-constrained platforms. Second, on LLVIP and FLIR most competing numbers are taken from the original publications under their own protocols, so the controlled comparisons rest on UAV2UAV, the ablations, and the cross-architecture study. Third, UAV2UAV covers multi-rotor air-to-air scenarios with a single target per frame; extending it to multiple targets, fixed-wing platforms, and other aerial object classes would broaden its coverage. Fourth, FuseBack processes frames independently and does not exploit temporal or ego-motion cues, which are informative for air-to-air detection. Finally, the mountain scenes remain the hardest subset (Table~\ref{tab:scene_analysis}), indicating that terrain clutter with variable thermal signatures is still an open challenge.

\section{Conclusion}
\label{sec:conclusion}

We presented \textbf{FuseBack}, an RGB--IR detector that feeds decoupled fused semantics back to guide modality-specific feature extraction, together with \textbf{UAV2UAV}, the first large-scale geometrically aligned RGB--IR air-to-air benchmark for multi-rotor detection. A spectro-semantic purifier removes noise and clutter before fusion, and feedback-guided aggregation routes the fused consensus of one level into the modality-specific encoder of the next level within a single forward pass. FuseBack attains state-of-the-art results on LLVIP and UAV2UAV, the best mAP@50 on FLIR, and transfers to YOLOv8, Faster R-CNN, and Deformable DETR. Ablations isolate the contribution of fusion guidance from that of an extra refinement module, and representation-level analysis shows that the feedback raises target-to-background distinctiveness most for the initially weaker modality.

\section*{Ethical Considerations}
\label{sec:ethics}
UAV2UAV contains no personally identifiable information: all imagery captures multi-rotor UAVs in flight, and collection complied with local aviation regulations. The intended use is civil airspace-safety research (e.g., detect-and-avoid and airspace monitoring). We also note the dual-use nature of air-to-air detection: capabilities intended for collision avoidance and airspace protection could in principle be directed against lawful UAV operations. To limit misuse, the dataset will be released under a research-only license whose terms prohibit redistribution and non-research applications.

\section*{Declaration of Competing Interest}
The authors declare that they have no known competing financial interests or personal relationships that could have appeared to influence the work reported in this paper.

\section*{Data Availability}
The UAV2UAV dataset, its fixed split, and the code will be made publicly available upon acceptance under a research-only license. LLVIP and FLIR are publicly available.

\bibliographystyle{elsarticle-num-names}
\bibliography{main}

\end{document}